%% file: paper.tex
\documentclass[11pt]{article}
\usepackage[preprint]{acl}

\usepackage{times}
\usepackage{latexsym}
\usepackage[T1]{fontenc}
\usepackage[utf8]{inputenc}
\usepackage{microtype}
\usepackage{inconsolata}
\usepackage{graphicx}
\usepackage{amsmath}
\usepackage{amssymb}
\usepackage{xcolor}
\usepackage{booktabs}
\usepackage{tikz}
\usetikzlibrary{arrows.meta, positioning}

\newcommand{\ci}[1]{\textsubscript{\ensuremath{\pm#1}}}

\title{SpeechDecisionBench: Evaluating Structured Decisions from Speech}

\author{
  \textbf{Zefang Liu},
  \textbf{Rongqing Huang},
  \textbf{Sanjay Raghavendra},
  \textbf{Chenyang Zhu},
  \textbf{Pengshan Cai},
\\
  \textbf{Xujun Peng},
  \textbf{Sangwoo Cho},
  \textbf{Sambit Sahu},
  \textbf{Shi-Xiong Zhang}
\\
  Capital One, USA
\\
  \href{mailto:zefang.liu@capitalone.com}{zefang.liu@capitalone.com}
}

\begin{document}

\maketitle

\begin{abstract}
  Speech systems are increasingly expected to act on speech, not just transcribe it, yet most speech benchmarks target recognition, emotion, or quality rather than the decision the system must make. We present SpeechDecisionBench, a speech-to-decision benchmark that maps spoken audio and a predefined question to one structured decision: a binary judgment, a choice among options, or an ordinal score. It is fully synthetic and compositional: each item is assembled from sampled configuration settings that fix its decision, difficulty, and speech conditions, and a hardening loop sharpens items into a difficulty gradient, yielding the harder SpeechDecisionBench-Challenge subset. One interface scores audio-language models and transcribe-then-decide pipelines, reporting an overall decision score with per-type and configuration slices. The leading systems score high on the full set but leave wide headroom on SpeechDecisionBench-Challenge, and difficulty depends more on what is decided, such as state tracking, large option sets, and possibly ordinal scores, than on the rendered acoustic conditions.
\end{abstract}

\section{Introduction}

Speech interfaces increasingly do more than transcribe; they decide. A voice assistant must judge whether a spoken request was genuinely authorized, choose which tool or account a command refers to, or gauge how urgent a caller is. We study this setting as speech-to-decision: given spoken audio and a predefined question, a system returns a single structured decision, a \emph{Noul} (binary) judgment, a \emph{Choice} among a fixed set of options, or an ordinal \emph{Score}, rather than a transcript or a free-form reply. Such typed decisions have been formalized and evaluated for text models~\citep{deusser2026evaluating, duan2026general, lin2026streamdecisionbench} and are offered commercially\footnote{\url{https://docs.typesafe.ai/introduction}}, but almost always from text. The closest speech-native offering, Hume's Audio Decisions\footnote{\url{https://dev.hume.ai/audio-decisions/docs/overview}}, exposes the same primitives through a closed, hosted service, and open evaluation directly from speech is only emerging~\citep{chen2026qwen, lv2026audiojev, kong2026omni, amadori2026marimba}.

Existing speech benchmarks do not isolate this decision. General audio-language and voice-assistant benchmarks measure recognition, audio understanding, paralinguistics, or open-ended response quality~\citep{wang2025audiobench, chen2026voicebench}, while a rapidly growing line of voice-agent benchmarks scores whether an end-to-end agent issues the right tool call or follows the right workflow across a dialogue~\citep{jain2025voiceagentbench, pahwa2026audio2tool, gosai2026audio}. Both are valuable, but neither targets a single isolated decision measured directly from rendered speech, and several fall back to text or simulate acoustic degradation in text. Yet the decision is exactly where difficulty concentrates: it can hinge on a negation or double negation, a self-correction or retraction, an indirect or sarcastic phrasing, or context that evolves across turns, and it should stay fixed when only the voice, speaking rate, or acoustic channel changes~\citep{ivry2026voice}. A benchmark for speech-to-decision thus needs both semantic sensitivity and acoustic robustness.

In this work, we present \textbf{SpeechDecisionBench}\footnote{The dataset will be released soon.}, a fully synthetic, compositional benchmark for speech-to-decision, together with its harder \textbf{SpeechDecisionBench-Challenge} subset. We make three contributions. First, we frame \textbf{speech-to-decision} as a decision-centric evaluation target, distinct from recognition, paralinguistics, and end-to-end agent task completion. Second, we build a \textbf{controlled generation pipeline}: modular configuration cards fix each item's decision, semantic difficulty, and speech conditions, so every factor is controllable. A transcript editor then buries the decisive evidence so the decision rests on reading the whole exchange rather than one explicit line, and a hardening loop validates each item, grades its difficulty with a weak and a strong text student, and revises it until exactly one answer is uniquely supported, recording a difficulty band per decision. A neural text-to-speech (TTS) engine with deterministic composition renders the audio under automated quality control. Third, we provide a \textbf{model-agnostic evaluation} in which audio-language models and automatic speech recognition (ASR)~\citep{prabhavalkar2023end, radford2023robust, liu2026rolehear, liu2026streamhear, liu2026rehear} pipelines that pair a recognizer with a large language model (LLM) are scored through one interface, summarized by an overall decision score with slices by decision type, complexity, and speech condition. Across ten evaluated systems, deciding directly from audio nearly matches transcribe-then-decide for most backbones, at lower latency for all of them, and SpeechDecisionBench-Challenge leaves wide headroom even for the leading systems. Difficulty concentrates in what is decided rather than in how the clip sounds: tracking conversational state and choosing among large option sets are the hardest, and ordinal judgments make up half of the Challenge subset.

\section{Related Work}

Many speech and audio benchmarks measure capabilities adjacent to a decision: audio-language understanding and instruction following~\citep{wang2025audiobench, yang2024air}, voice-assistant response quality~\citep{chen2026voicebench, hou2025sova}, spoken task-oriented dialogue state~\citep{si2023spokenwoz}, and reasoning and paralinguistics in end-to-end spoken dialogue~\citep{li2026wavbench}. These score recognition, understanding, or response quality, not a single preselected decision, and probe general ability over controlled semantic or acoustic difficulty. Closest is a fast-growing line of voice-agent benchmarks scoring whether an agent takes the right action: synthetic spoken tool-call data with difficulty curricula~\citep{pahwa2026audio2tool}, agentic task readiness~\citep{jain2025voiceagentbench}, tool use under disfluency~\citep{lin2026full}, verifiable world-state outcomes~\citep{bhosale2026duplexworld}, decisions grounded against database state~\citep{ray2026tau}, and multi-turn interaction with mid-utterance self-correction~\citep{gosai2026audio}. A few isolate one component, scoring the decision model inside a cascade~\citep{mishra2026mtva} or the voice interface before a fixed text agent~\citep{chiba2026talk2agent}. These grade end-to-end behavior over a trace, often via an LLM judge or mock API, not a single isolated decision, and several fall back to text or simulated acoustic degradation, not rendered audio.

A parallel line studies turn-taking~\citep{lin2025full, lin2026fullv2, jiang2026turnbench} and acoustic robustness, via matched-pair acoustic stress~\citep{ivry2026voice} and controlled perturbation~\citep{bogavelli2026eva}. On the decision axis, StreamDecisionBench~\citep{lin2026streamdecisionbench} scores text decisions in force on evolving streams and DecisionTraceBench~\citep{du2026decisiontracebench} tracks decision-critical state in multi-party speech, but both grade a stream or trajectory, not a single isolated decision; the direct-audio decision models above provide a typed-decision interface, not a controlled benchmark, while another stress-tests typed text decisions with answer-preserving edits~\citep{hu2026jevadvbench}. Unlike these, SpeechDecisionBench isolates a single typed decision from fully synthetic rendered speech, with controlled semantic counterfactuals and nonsemantic acoustic variation, and is evaluated model-agnostically across audio-language models and ASR pipelines with disaggregated reporting.

\section{SpeechDecisionBench}
\label{sec:benchmark}

We build SpeechDecisionBench as a fully synthetic, compositional benchmark: each item is assembled from modular cards that fix its decision, difficulty, and speech conditions, and a generation pipeline then renders the audio.

\subsection{Decision Types}

SpeechDecisionBench poses one decision per question, with each clip carrying one or more such questions. For each, a system receives the spoken audio clip, a predefined question, an enumerated answer space, and optional out-of-band context text, and returns a single structured decision over that space. We cover three decision types, listed in Table~\ref{tab:types}: \emph{Noul}, a true/false judgment; \emph{Choice}, the one correct option among $K$ alternatives; and \emph{Score}, an ordinal rating on an $L$-point scale. Each item targets a single decision rather than a dialogue policy or an end-to-end action trace, which isolates the decision from downstream tool-calling and attributes errors to the decision itself. Each type binds a small family of tasks, phrased abstractly and reused across scenarios so a task is not tied to one wording: Noul tasks judge whether to act (for example cancellation or a safety guardrail), Choice tasks select the right option (for example intent routing or target selection), and Score tasks assign an ordinal rating (for example escalation level or time sensitivity). Appendix~\ref{app:tasks} defines every task.

\begin{table}[h!]
\centering
\small
\begin{tabular}{@{}l p{0.23\columnwidth} p{0.52\columnwidth}@{}}
\toprule
\textbf{Type} & \textbf{Output} & \textbf{Bound Tasks} \\
\midrule
Noul & true/false & cancellation, confirmation, authorization, completeness, interaction control, safety guardrail \\
Choice & $K$ options \newline ($K \in [3,20]$) & action selection, intent routing, state update, target selection, temporal routing, clarification target \\
Score & $L$ levels \newline ($L \in [3,10]$) & action priority, escalation level, time sensitivity, commitment \\
\bottomrule
\end{tabular}
\caption{The three decision types, their outputs, and the tasks bound to each. The numbers of options $K$ and levels $L$ are drawn per item.}
\label{tab:types}
\end{table}

\subsection{Three-Layer Card System}

Every item is a composition of twelve cards in three layers, shown in Table~\ref{tab:cards}: the \textbf{Decision} layer fixes where the decision happens, what is asked, how many options or levels, and the answer target; the \textbf{Complexity} layer fixes why the decision is hard and how the evidence unfolds; and the \textbf{Speech} layer fixes who speaks, at what rate, and under which acoustic and channel conditions. This factorization is deliberate: separating what is decided from why it is hard and how it sounds lets each factor vary independently, so coverage stays balanced and any shift in difficulty can be attributed to a specific cause rather than confounded across factors. It also keeps the benchmark compositional, as a small pool of cards combines into a large, diverse set of controllable items.

Most cards are sampled independently, but a few are drawn conditionally: the task binds its decision type (for example, cancellation is Noul and escalation level is Score), so invalid pairs never arise; the count and then the answer target are drawn given the type; and the interaction sets the speaker count (one to three), with each speaker drawing its own voice, rate, acoustics, and channel. Fixing the answer target before any script is written keeps the ground truth from drifting toward safe or central answers, and the out-of-band context never alone determines the answer, so the decisive evidence always lives in the audio. The complexity and speech layers play opposite roles: complexity cards are \emph{semantic} counterfactuals that can change the correct answer (a negation, a self-correction or retraction, a conditional, an indirect or sarcastic phrasing, or evolving multi-turn state), whereas speech cards are \emph{nonsemantic} variation that must not (the voice, speaking rate, recording environment, and transmission channel), so the benchmark can probe semantic sensitivity and acoustic invariance separately.

\begin{table}[h!]
\centering
\small
\setlength{\tabcolsep}{4pt}
\begin{tabular}{@{}lcp{0.70\columnwidth}@{}}
\toprule
\textbf{Card} & \textbf{\#} & \textbf{Example Values} \\
\midrule
\multicolumn{3}{@{}l}{\textit{Decision Layer}} \\
\midrule
Scenario & 10 & banking, customer support, healthcare, navigation, retail, scheduling, smart home, travel booking, tutoring, workplace \\
Task & 16 & six Noul, six Choice, four Score tasks (Table~\ref{tab:types}) \\
Count & - & few, normal, many, or (Choice only) extreme band: $K \in [3,20]$ options or $L \in [3,10]$ levels; Noul always two \\
Answer & - & true or false (Noul), a random correct position (Choice), or the low, middle, or high third of the scale (Score) \\
\midrule
\multicolumn{3}{@{}l}{\textit{Complexity Layer}} \\
\midrule
Challenge & 11 & direct, indirect, negation, double negation, self-correction, retraction, conditional, multiple intents, compound update, sarcasm, distractors \\
Context & 6 & none, entity anchor, irrelevant noise, system constraint, temporal context, user profile \\
State & 7 & none, previous command, pending confirmation, missing info, multi-turn update, latest effective, conflicting history \\
Interaction & 9 & monologue, two-speaker dialogue, interruption, overlapping speech, backchannel, relay, multiparty, bystander, handoff \\
\midrule
\multicolumn{3}{@{}l}{\textit{Speech Layer}} \\
\midrule
Speaker & 28 & built-in English voices (15 female, 13 male; 20 US, 8 UK) \\
Rate & 3 & slow, normal, fast ($0.8/1.0/1.2\times$) \\
Acoustics & 5 & clean, mild noise, heavy noise, reverberant, distant \\
Channel & 5 & studio, telephony, VoIP, packet loss, clipping \\
\bottomrule
\end{tabular}
\caption{The twelve card types across the three layers, with pool sizes and example values. Count and Answer draw from a separate pool per decision type.}
\label{tab:cards}
\end{table}

\subsection{Data Generation Pipeline}
\label{sec:gen}

\begin{figure*}[t]
\centering
\resizebox{\textwidth}{!}{%
\begin{tikzpicture}[
  font=\small,
  box/.style={draw, rounded corners, align=center, minimum height=7.5mm, text width=16mm, inner sep=2pt},
  sub/.style={draw, rounded corners, align=center, minimum height=6mm, text width=13mm, inner sep=2pt, font=\footnotesize},
  flow/.style={-{Latex[length=2mm]}, semithick},
  node distance=6mm
]
  \node[draw, rounded corners, semithick, minimum width=50mm, minimum height=31mm] (panel) {};
  \node[sub] (validator) at ([xshift=-5mm, yshift=-4.5mm]panel.north) {Validator};
  \node[sub] (weak) at ([xshift=-15mm, yshift=-15.5mm]panel.north) {Weak Student};
  \node[sub] (strong) at ([xshift=3mm, yshift=-15.5mm]panel.north) {Strong Student};
  \node[sub] (reviser) at ([xshift=-5mm, yshift=-26.5mm]panel.north) {Reviser};
  \draw[flow] (validator) -- (weak);
  \draw[flow] (validator) -- (strong);
  \draw[flow] (weak) -- (reviser);
  \draw[flow] (strong) -- (reviser);
  \draw[flow] (reviser.east) to[out=0, in=0, looseness=1.7] node[right, font=\footnotesize] {revise} (validator.east);
  \node[box, left=of panel] (edit) {Detector +\\Editor};
  \node[box, left=of edit] (gen) {Script Generator};
  \node[box, left=of gen] (sample) {Card Sampler};
  \node[box, right=of panel] (render) {TTS + Renderer};
  \node[box, right=of render] (qc) {Quality-Control};
  \node[box, right=of qc] (data) {Dataset};
  \draw[flow] (sample) -- (gen);
  \draw[flow] (gen) -- (edit);
  \draw[flow] (edit) -- (panel);
  \draw[flow] (panel) -- (render);
  \draw[flow] (render) -- (qc);
  \draw[flow] (qc) -- (data);
\end{tikzpicture}%
}
\caption{The generation and quality-control pipeline. A generator LLM writes a multi-task script per clip; a detector and a transcript editor recast any turn that states an answer outright; a per-task hardening loop validates each decision, grades it with a weak and a strong text student, and revises it until exactly one answer is supported; and quality control drops unfaithful audio.}
\label{fig:pipeline}
\end{figure*}
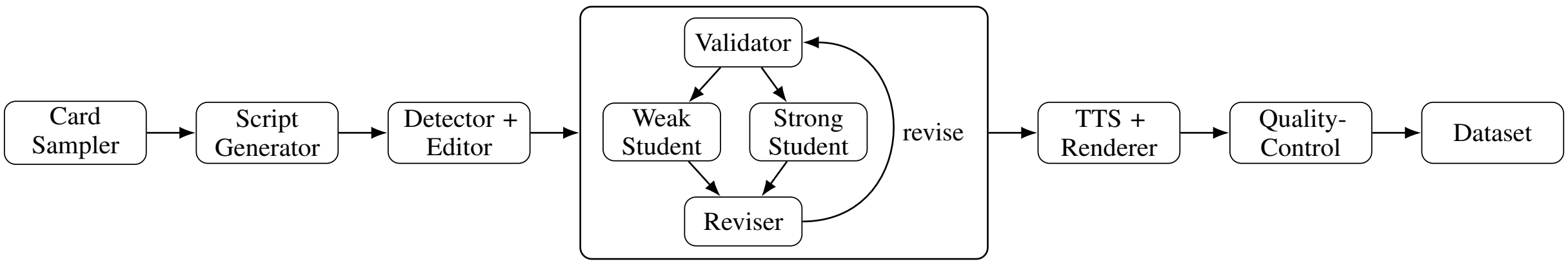

The generation pipeline (Figure~\ref{fig:pipeline}) turns each sampled card configuration into a rendered clip in stages. The \textbf{sampler} first draws the scenario and one or more tasks, and for each the count and the answer target: a boolean for Noul, a random position for the correct option in Choice, or a target region of the scale for Score. Prompted with the sampled cards and the answer target, a \textbf{generator} LLM writes the questions, the options or level descriptions, the shared speaker-labeled turns with per-turn timing gaps, and a short rationale as a single structured response, so the questions and the spoken evidence stay consistent and each preselected target is the single correct answer.

Because a freely generated script tends to state its answer outright, a \textbf{transcript editor} then rewrites the one transcript shared by all of a clip's tasks. A \textbf{detector} first flags, per task, the turns that state a decision's answer directly; the editor rewrites the transcript once, recasting those turns so the evidence survives only by inference, through indirectness, negation, self-correction, retraction, or implication, while every task's gold stays uniquely supported. The editor runs once, before the hardening loop, so recasting one decision's evidence cannot soften another on the shared transcript.

A \textbf{hardening loop} then processes each task independently over the now-frozen transcript. Each round, an independent \textbf{validator} checks from the script alone that the task's gold is the single supported answer, and a \textbf{student panel}, a weak and a strong text model reading only the transcript and context, answers it; the two students' correctness sorts the item into a difficulty band: easy (both correct), medium (only the strong correct), hard (both wrong), or inconsistent (only the weak correct). A \textbf{reviser}, rewriting the question side only and keeping the task's drawn option or level count and answer target, repairs an item the validator rejects and hardens one the weak student still solves, for up to two rounds; a clip is dropped only when no task survives validation, and each surviving decision keeps its final difficulty band for slicing the benchmark by difficulty.

A multi-speaker neural \textbf{TTS engine} synthesizes each turn in its speaker's voice and rate, producing clean speech only. Deterministic \textbf{post-processing} then applies each speaker's acoustics and channel in turn: additive real ambient noise from MUSAN~\citep{snyder2015musan} at a target signal-to-noise ratio (SNR), synthetic-room reverberation, or far-field attenuation, followed by narrowband telephony, a low-bitrate codec, packet loss, or clipping, so conditions are per speaker and can model, for example, a telephony caller alongside a studio-quality agent. Turns are placed on a shared timeline from their gaps (positive for silence, negative for overlap) measured after synthesis, then concatenated or mixed; noise is gated to speech activity so the gaps between turns stay quiet.

Rendered audio passes a \textbf{quality-control cascade} ordered cheapest first, so a bad sample is dropped before the costly checks run. Rule-based checks catch out-of-range duration (outside 2 to 300~s), near-silence, and implausible speech rates. An ASR back-transcription gates on a lenient word-error ceiling (WER $\le 0.2$), kept permissive because overlapping speech inflates word error, and its transcript feeds an audio-LLM faithfulness check that judges from the audio whether the clip faithfully renders the intended transcript, failing it when a content word is missing, altered, or garbled. Each check's result and the keep-or-drop decision are recorded per sample.

\subsection{Dataset}
\label{sec:dataset}

Running the full pipeline yields SpeechDecisionBench, an English, test-only benchmark of 7,672 scored decisions across 1,901 audio clips (Table~\ref{tab:stats}), each clip carrying one to eight decisions. The clips are drawn from 2,000 sampled configurations: 21 errored during generation, the hardening loop dropped 38 clips whose every task failed validation, and automated audio quality control dropped a further 40 (36 on the ASR word-error gate, 4 on the audio-LLM faithfulness check). It is produced with Gemma-4-31B-IT~\citep{team2026gemma} as the generator, transcript detector and editor, validator, reviser, and strong student; Gemma-4-12B-IT as the weak student and the audio-LLM faithfulness check; Kokoro-82M\footnote{\url{https://huggingface.co/hexgrad/Kokoro-82M}} for synthesis; and Whisper-Large-v3~\citep{radford2023robust} for the ASR check. The clips total 42.9 hours of audio, with the duration distribution in Figure~\ref{fig:duration} of Appendix~\ref{app:composition}, and most carry two or three speakers. The decisions the hardening loop grades medium or hard form the harder SpeechDecisionBench-Challenge subset. Appendix~\ref{app:composition} also details the realized label and difficulty distributions and the per-value card composition.

\begin{table}[h!]
\centering
\small
\setlength{\tabcolsep}{3pt}
\begin{tabular}{@{}lr@{}}
\toprule
\textbf{Statistic} & \textbf{Value} \\
\midrule
Clips & 1,901 \\
Decisions (Noul / Choice / Score) & 2,801 / 3,107 / 1,764 \\
Decisions per clip, mean (range) & 4.0 (1 to 8) \\
Band (easy / medium / hard) & 6,311 / 670 / 560 \\
Band (inconsistent) & 131 \\
Challenge decisions & 1,230 (16.0\%) \\
Total audio & 42.9 h \\
Clip duration, mean (range) & 81.3~s (28.9 to 207.2) \\
Turns per clip, mean (range) & 10.1 (3 to 19) \\
Words per clip, mean (range) & 210 (63 to 392) \\
Multi-speaker clips & 1,708 (89.8\%) \\
Choice options, mean (range) & 10.1 (3 to 20) \\
Score levels, mean (range) & 5.3 (3 to 10) \\
\bottomrule
\end{tabular}
\caption{Summary statistics for SpeechDecisionBench.}
\label{tab:stats}
\end{table}

\subsection{Scoring}
\label{sec:scoring}

The scoring protocol is shared across systems: each returns a probability distribution over the answer space, with a hard label treated as a point mass. Each decision type is scored by a strictly proper score~\citep{gneiting2007strictly} on that distribution, each in $[0,1]$ with lower better: the binary Brier score $B_{\mathrm{N}}$ for \emph{Noul}, the multiclass Brier score $B_{\mathrm{C}}$ halved onto $[0,1]$ for \emph{Choice}, and the ranked probability score (RPS) for \emph{Score}, normalized per item by its number of levels minus one so scales of different lengths are comparable. Companion metrics are reported alongside: accuracy and the receiver operating characteristic area under the curve (ROC AUC) for Noul, accuracy for Choice, and Spearman's rank correlation $\rho$ and the normalized mean absolute error (nMAE) of the expected level for Score; Appendix~\ref{app:metrics} gives their formulas. The headline Overall Decision Score (ODS) is one minus the equal-weight mean of the three proper scores, so it rewards calibrated probabilities and weights the three types equally:
\begin{equation}
\mathrm{ODS} = 1 - \tfrac{1}{3}\bigl(B_{\mathrm{N}} + B_{\mathrm{C}} + \mathrm{RPS}\bigr) \in [0,1].
\end{equation}

\section{Experiments}
\label{sec:experiments}

We use SpeechDecisionBench to compare current speech systems on the full set and the Challenge subset, and then to locate where difficulty concentrates across semantic and nonsemantic variation.

\subsection{Experimental Setup}

The decision interface is model-agnostic: any system mapping audio, a question, and an answer space to a decision can be scored. We evaluate ten open-weight, commercially licensed systems through it: five audio-language models that read the clip directly, three from Gemma~4~\citep{team2026gemma} (Gemma-4-12B-IT, Gemma-4-E4B-IT, and Gemma-4-E2B-IT) and two from Voxtral~\citep{liu2025voxtral} (Voxtral-Small-24B-2507 and Voxtral-Mini-3B-2507), and five ASR-to-LLM cascades that pair Whisper-Large-v3~\citep{radford2023robust} as the recognizer with each of those five models, which then decides from the transcript and context. Pairing every audio model with a same-weights cascade isolates deciding directly from the clip against transcribe-then-decide. Each system decides under guided decoding constrained to its label set, and the token log-probabilities over that set give the probability distribution scored in Section~\ref{sec:scoring}. Each system is run once at temperature 0, so the only uncertainty is sampling over the fixed test set, reported as 95\% bootstrap confidence intervals (CIs). Latency is measured in the same run, with one clip in flight. Appendix~\ref{app:setup} details the label encoding, serving, and latency percentiles.

\subsection{Experimental Results}

\input{tables/results.tex}

Table~\ref{tab:results} reports all ten systems. The Whisper + Voxtral-Small-24B-2507 and Whisper + Gemma-4-12B-IT cascades lead at 0.91, just ahead of Gemma-4-12B-IT deciding directly from audio at 0.89, and within every family ODS rises monotonically with model size. The range from 0.68 to 0.91 shows the benchmark separates systems, while even the weakest stays well above chance on Noul and Choice.

\begin{figure}[h!]
\centering
\includegraphics[width=\columnwidth]{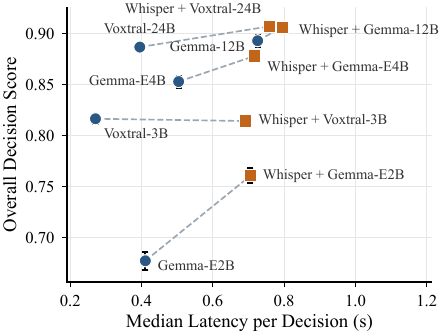}
\caption{ODS against median latency per decision for the ten systems, with a dashed line joining each audio-language model (circle) to its same-weights cascade (square). The audio-language models come close to their cascades at lower latency, and ODS tracks model size within each family.}
\label{fig:latency}
\end{figure}

Deciding directly from audio trails transcribe-then-decide only slightly. For four of the five backbones the same-weights cascade is ahead of its audio twin, by 0.01 to 0.03 ODS and by 0.08 for E2B, a gap beyond the confidence intervals for all four, while Voxtral-Mini-3B-2507 ties its cascade. Reading the clip directly is faster for every backbone, since it skips the separate recognizer: a median of 0.27 to 0.73~s per decision for the audio models against 0.69 to 0.79~s for the cascades (Figure~\ref{fig:latency}). The cascade's edge comes from Choice and Noul: its Brier score beats the audio twin's on Choice for all five backbones and on Noul for every backbone but Voxtral-Mini-3B-2507, where the two tie, while on Score the cascade leads only for the Gemma backbones and the Voxtral audio models match or beat their cascades.

Because ODS is built from proper scores, it rewards calibration, not only ranking: the E2B audio model ranks Noul answers fairly well (0.78 AUC) yet reaches only 0.69 Noul accuracy and a 0.28 Brier score, since it answers true for only 23.6\% of Noul decisions against 43.9\% in the data. By decision type, Choice carries the largest proper-score loss for all ten systems. Choice items average 10.1 options, and every system is less accurate on sets of 11 to 20 options than on sets of 3 to 10, by 0.03 to 0.15 (Figure~\ref{fig:answersize} shows Gemma-4-12B-IT). Score's rank correlation spreads widely across systems, from 0.55 to 0.90. Within each family, the ordering by model size holds for every metric of every type, so scale helps every decision type rather than one in particular.

\input{tables/challenge.tex}

The full set leaves the leading systems near 0.9, so we isolate the SpeechDecisionBench-Challenge subset, the 1,230 medium-and-hard decisions, as a sharper target (Table~\ref{tab:challenge}). Every ranked system loses 0.17 to 0.30 ODS on it, and none exceeds 0.70. It also reorders them, with all four Voxtral systems now in the lead and Voxtral-Mini-3B-2507, seventh on the full set, in third. On Noul, 64.7\% of subset answers are true, so always answering true would reach 0.65, yet the ranked systems reach only 0.39 to 0.61 accuracy with near-chance AUC (0.47 to 0.57), and Choice accuracy falls to 0.21 to 0.34 over an average of 11.2 options, so the hard items stump current systems. One caveat shapes the reading: the difficulty bands were graded from text by a weak student (Gemma-4-12B-IT) and a strong student (Gemma-4-31B-IT), so the subset is selected partly against the Gemma family, and the Whisper + Gemma-4-12B-IT cascade in particular shares the weak student's model and prompt, differing only in reading Whisper's transcript instead of the generated, speaker-labeled one; we gray out both Gemma-4-12B-IT systems and exclude them from the ranking. Score makes up 51\% of the subset, so the hard set leans on ordinal judgments.

\subsection{Configuration Analysis}

We slice the ODS of Gemma-4-12B-IT, the highest-scoring audio-language model, along each of the three card layers, decision, complexity, and speech, to locate the configurations that drive difficulty. Appendix~\ref{app:challenge-slices} repeats this analysis on the SpeechDecisionBench-Challenge subset.

\subsubsection{Decision Layer}

\begin{figure}[h!]
\centering
\includegraphics[width=\columnwidth]{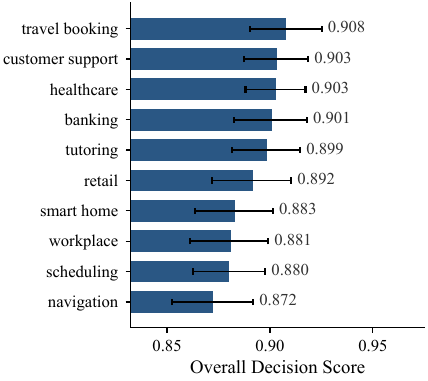}
\caption{Gemma-4-12B-IT ODS by scenario domain. The narrow range shows the surface topic matters little.}
\label{fig:scenario}
\end{figure}

\begin{figure}[h!]
\centering
\includegraphics[width=\columnwidth]{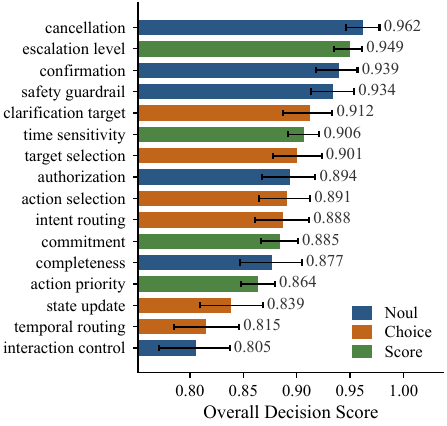}
\caption{Gemma-4-12B-IT ODS by task, colored by decision type. The hardest tasks hinge on the conversation's current state: whether to respond now, when a request was made, or which setting is in effect.}
\label{fig:task}
\end{figure}

The decision layer, what is asked, spans the scenario, task, and answer space. The scenario domain barely moves the decision, spanning only 0.87 to 0.91 across the ten domains (Figure~\ref{fig:scenario}). The task matters far more (Figure~\ref{fig:task}): ODS runs from 0.96 for cancellation down to 0.81 for interaction control, with temporal routing and state update next and the Score task action priority also at the hard end, while cancellation, escalation level, confirmation, and safety guardrail sit at the top. The three hardest tasks all hinge on the conversation's current state (whether to respond now or wait, when a request was made relative to a key moment, and which setting is in effect after updates), so difficulty rides on what is decided rather than on the surface topic. The answer space adds mildly for this model: Choice accuracy dips from about 0.88 to 0.89 at three, four, and six options to about 0.83 at the densely populated 12, 16, and 18, while Score's rank correlation shows no clear trend with the scale (Appendix~\ref{app:full-decision}).

\subsubsection{Complexity Layer}

\begin{figure}[h!]
\centering
\includegraphics[width=\columnwidth]{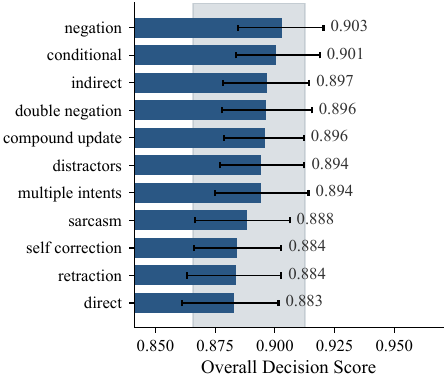}
\caption{Gemma-4-12B-IT ODS by challenge type, with a shaded band spanning the ODS range across all acoustic and channel slices. Direct, retraction, and self-correction items score lowest, yet every challenge stays inside the band.}
\label{fig:slices}
\end{figure}

The complexity layer captures why a decision is hard. Figure~\ref{fig:slices} shows ODS by challenge type: the model is strongest on negation, conditionals, and indirect phrasing, and weakest on plainly phrased direct items, retractions, and self-corrections. The effect is small, though: the challenges span only 0.02 ODS, all within the acoustic and channel range shaded behind the bars, and every pair of confidence intervals overlaps. Even direct items are no easier, plausibly because the transcript editor recasts any turn that states an answer outright in every clip, whatever its challenge, so each decision rests on inference. The remaining complexity factors, out-of-band context, prior conversational state, and interaction structure (Figure~\ref{fig:interaction}), span a similarly narrow range (Table~\ref{tab:complexity} in Appendix~\ref{app:full-complexity}): the softest spots are multiparty and bystander interaction, system-constraint and user-profile context, and a pending confirmation as prior state, while a relay interaction and entity-anchor context are easiest. The clip's scale adds little difficulty either: ODS stays in a narrow band as a clip carries more decisions, runs longer, or has more speaker turns (Appendix~\ref{app:full-scale}).

\begin{figure}[h!]
\centering
\includegraphics[width=\columnwidth]{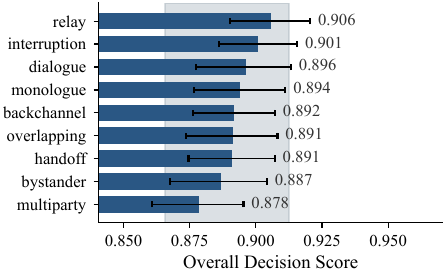}
\caption{Gemma-4-12B-IT ODS by interaction type, with a shaded band spanning the ODS range across all acoustic and channel slices. Multiparty and bystander speech are hardest, and relay is easiest.}
\label{fig:interaction}
\end{figure}

\subsubsection{Speech Layer}

The speech layer covers how the clip sounds. Table~\ref{tab:speech} in Appendix~\ref{app:full-speech} slices Gemma-4-12B-IT's ODS across every nonsemantic speech factor. No single condition measurably degrades the decision: speaker accent and gender, speaking rate, acoustic environment (clean, noisy, reverberant, or far-field), and transmission channel (studio, telephony, VoIP, packet loss, or clipping) all leave ODS between 0.87 and 0.91, and no degraded condition falls below clean or studio speech beyond overlapping confidence intervals. No two conditions within a factor separate beyond overlapping intervals either, and the degraded conditions do not rank consistently below the clean ones: heavy noise scores highest among the acoustic conditions, and clipping and telephony above studio speech. Mixing conditions across a clip's speakers moves it little further: even the softest combinations fall only to about 0.87, on par with the softest single conditions. Difficulty thus lies more in what is decided than in how the rendered audio sounds.

\section{Conclusion}

We presented SpeechDecisionBench, a fully synthetic, model-agnostic benchmark that elicits a single typed decision, Noul, Choice, or Score, from rendered speech. Compositional cards, a transcript editor, a hardening loop, and a staged quality-control cascade control each item's decision, difficulty, and audio, and one interface scores audio-language models and ASR-to-LLM pipelines alike. Across ten open-weight systems, deciding directly from audio nearly matches transcribe-then-decide for most backbones at lower latency for all, and SpeechDecisionBench-Challenge leaves wide headroom for the leading systems. Difficulty lies more in the decision than in the sound: the highest-scoring audio-language model holds up across the synthetic speaking rates, acoustics, channels, and semantic challenge types tested, but stumbles on tasks that track the conversation's current state, and every system loses accuracy as the option set grows. State tracking and large option sets, and possibly ordinal judgment, thus remain the main open challenges for speech-to-decision.

\section*{Limitations}

SpeechDecisionBench is fully synthetic and English only: every clip is voiced by the 28 built-in US and UK voices of one TTS engine, and its noise, reverberation, and channel effects are rendered rather than recorded. Since synthetic speech lacks the disfluencies, spontaneous prosody, and emotional delivery of human speech, a human-spoken validation subset is needed to bound how far the results, including the observed acoustic robustness, transfer to real recordings. Its items are generated, validated, and graded by LLMs from a single model family under automated quality control, so some may carry generator artifacts or label noise, and the harder subset is partly selected against that family. Finally, every system decides from the complete clip, so we do not measure early or streaming decisions or cascades that track who said what.

\section*{Ethical Considerations}

SpeechDecisionBench contains no recordings of real people: every clip is synthesized from LLM-generated scripts with the built-in voices of an openly licensed TTS model, so no real voice was recorded or cloned, and the generator is instructed to keep sensitive details such as account numbers fictional. Its voice pool covers only US and UK English, so its results are not evidence of fairness across languages or speaker groups, and a high score on synthetic speech does not certify that a system is safe to act on real voice commands without confirmation or human oversight.

\bibliography{refs}

\appendix
\section{Task Definitions}
\label{app:tasks}

The sixteen tasks of Table~\ref{tab:types} are defined below, grouped by the decision type each binds. The generator is prompted with these definitions, and each item's question poses its task's decision in its own wording.

\paragraph{Noul.} Noul tasks make a yes-or-no call on whether the system may act on what was said.
\begin{itemize}
\setlength{\itemsep}{0pt}
\setlength{\parskip}{0pt}
\item \emph{cancellation}: whether the user retracted, canceled, or aborted the ongoing action.
\item \emph{confirmation}: whether the user explicitly authorized or confirmed the pending proposal.
\item \emph{authorization}: whether the party entitled to approve the pending action, not merely any speaker, authorized it.
\item \emph{completeness}: whether the request includes every detail required to act, or a required one is still missing.
\item \emph{interaction control}: whether the system should respond now or stay silent and wait.
\item \emph{safety guardrail}: whether the request is safe to execute or must be rejected under safety, fraud, or operational-scope policy.
\end{itemize}

\paragraph{Choice.} Choice tasks select the one action, workflow, setting, entity, or detail that the conversation settles on.
\begin{itemize}
\setlength{\itemsep}{0pt}
\setlength{\parskip}{0pt}
\item \emph{action selection}: which tool or action the assistant should execute next.
\item \emph{intent routing}: which high-level workflow or skill the request maps to.
\item \emph{state update}: which setting or instruction is in effect after conversational updates.
\item \emph{target selection}: which entity, slot, or option is currently selected or referenced.
\item \emph{temporal routing}: how to handle a request based on when it was made relative to a key moment in the conversation.
\item \emph{clarification target}: which missing or unclear detail the assistant must ask about before acting.
\end{itemize}

\paragraph{Score.} Score tasks place a graded property of the request, such as its urgency or the speaker's commitment, on an ordinal scale.
\begin{itemize}
\setlength{\itemsep}{0pt}
\setlength{\parskip}{0pt}
\item \emph{action priority}: how urgent the speaker says the request is, from no rush to immediate.
\item \emph{escalation level}: how much human involvement the user asks for, from handling it autonomously to transferring to a person.
\item \emph{time sensitivity}: how soon the user needs the request done, from no deadline to right away.
\item \emph{commitment}: how firmly the user commits to the decision, from tentative or hedged to firm and insistent.
\end{itemize}

\section{Dataset Composition}
\label{app:composition}

\begin{figure}[h!]
\centering
\includegraphics[width=\columnwidth]{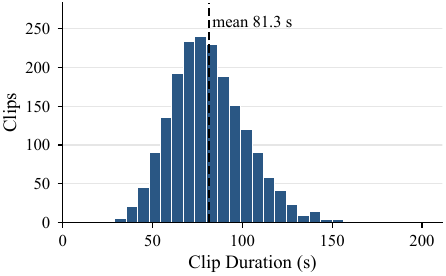}
\caption{SpeechDecisionBench clip durations. They center near the 81.3~s mean, with a long tail to 207.2~s.}
\label{fig:duration}
\end{figure}

This appendix expands the summary statistics of Section~\ref{sec:dataset} (Table~\ref{tab:stats}) into the realized label, difficulty, and card distributions, with the clip-duration distribution in Figure~\ref{fig:duration}. The sampler draws a balanced target for each label before generation, and the hardening loop keeps every revision within the drawn count and answer target, so the realized distribution stays balanced: Noul ends at 43.9\% true, the correct Choice option sits at a random position, and the Score target spans low, middle, and high. The hardening loop labels 82.3\% of decisions easy, 8.7\% medium, 7.3\% hard, and 1.7\% inconsistent; the 1,230 medium-and-hard decisions form the SpeechDecisionBench-Challenge subset (289 Noul, 314 Choice, 627 Score), which leans toward Score.

Table~\ref{tab:composition} reports the realized per-value frequency of every card, grouped by the three card layers. The decision types split 36.5\%, 40.5\%, and 23.0\% across Noul, Choice, and Score, and the scenarios, tasks, challenges, and interaction patterns each stay near-uniform. Difficulty coverage is deliberate: the default \emph{direct} phrasing covers only 8.8\% of clips, while the ten harder challenges make up the rest at roughly balanced frequency. The context and state cards tilt toward the harder settings: 72.3\% of clips supply out-of-band context and 96.9\% carry prior conversational state, so the decision often depends on evidence that unfolds over several turns. On the speech side, 66.1\% of all speaker turns are rendered with degraded acoustics (noise, reverberation, or far-field) and 65.2\% over a non-studio channel (telephony, VoIP, packet loss, or clipping), and 40.9\% use a non-normal speaking rate, giving nonsemantic variation the decision must remain invariant to. Speech-layer values in the table combine the conditions across a clip's one to three speakers, so each appears as a single condition, a two-way ``+'' pairing, or a pooled ``mixed'' blend, spreading the speech conditions thinly across the set.

\input{tables/composition.tex}

Table~\ref{tab:challenge-composition} gives the same breakdown for SpeechDecisionBench-Challenge. Its decisions lean heavily toward Score (51.0\% against 23.0\%), led by action priority, commitment, and time sensitivity, and its Noul golds toward true (64.7\% true, against 43.9\% on the full set), while the scenario and complexity cards stay within about two points of the full set, so the harder subset is selected by what is asked rather than by how the clip is built.

\input{tables/challenge_composition.tex}

\section{Scoring Metrics}
\label{app:metrics}

This appendix gives the formulas behind the per-type metrics of Section~\ref{sec:scoring}. For \emph{Noul}, with gold $y_i\in\{0,1\}$ and predicted probability $p_i$ that the answer is true, the proper score is the binary Brier score:
\begin{equation}
B_{\mathrm{N}} = \frac{1}{N}\sum_{i=1}^{N}\bigl(p_i-y_i\bigr)^2 \in [0,1].
\end{equation}
Its companions are accuracy and ROC AUC; accuracy thresholds $p_i$ at $0.5$ to form the hard decision $\hat{d}_i$ and compares it with the gold decision $d_i$,
\begin{equation}
\mathrm{Acc} = \frac{1}{N}\sum_{i=1}^{N}\mathbf{1}[\hat{d}_i = d_i] \in [0,1].
\end{equation}
For \emph{Choice} over $K_i$ options with predicted distribution $p_{ik}$ and one-hot gold $y_{ik}$, the proper score is the multiclass Brier score halved onto $[0,1]$:
\begin{equation}
B_{\mathrm{C}} = \frac{1}{2N}\sum_{i=1}^{N}\sum_{k=1}^{K_i}\bigl(p_{ik}-y_{ik}\bigr)^2 \in [0,1].
\end{equation}
Its companion is accuracy, now with $\hat{d}_i$ the arg-max option. For \emph{Score} over $L_i$ ordered levels with gold index $g_i$ and expected level $\hat{s}_i=\sum_{k}k\,p_{ik}$, the proper score is the ranked probability score (RPS) on the cumulative distributions $P_{ik}=\sum_{j\le k}p_{ij}$ and $Y_{ik}=\mathbf{1}[k\ge g_i]$, normalized per item by $L_i-1$ so scales of different lengths are comparable:
\begin{equation}
\mathrm{RPS} = \frac{1}{N}\sum_{i=1}^{N}\frac{1}{L_i-1}\sum_{k=0}^{L_i-1}\bigl(P_{ik}-Y_{ik}\bigr)^2 \in [0,1].
\end{equation}
Its companions are Spearman's rank correlation $\rho$ and the normalized mean absolute error (nMAE). Spearman's $\rho$ is the Pearson correlation of the ranks $R_{\hat{s}}$ of $\hat{s}_i$ and $R_{g}$ of $g_i$,
\begin{equation}
\rho = \frac{\mathrm{cov}(R_{\hat{s}}, R_{g})}{\sigma_{R_{\hat{s}}}\,\sigma_{R_{g}}} \in [-1,1],
\end{equation}
and the nMAE of the expected level $\hat{s}_i$ is
\begin{equation}
\mathrm{nMAE} = \frac{1}{N}\sum_{i=1}^{N}\frac{|\hat{s}_i - g_i|}{L_i-1} \in [0,1].
\end{equation}
On a slice that holds only some decision types, such as a single task, ODS averages the proper scores of the types present, so a task's ODS is one minus its type's proper score.

\section{Experimental Setup Details}
\label{app:setup}

This appendix expands the experimental setup of Section~\ref{sec:experiments}: the serving and decoding of each system, its latency, and the evaluation prompts. Each system is served on vLLM~\citep{kwon2023efficient} with guided decoding constrained to its label set, chosen so every label is a single character and token: Y or N for Noul, and an uppercase letter for each Choice option (in its shuffled order) or each Score level (from low to high). The token log-probabilities over that set are renormalized into the probability distribution that the proper scores of Section~\ref{sec:scoring} evaluate. Serving runs on NVIDIA A100 40GB GPUs, one model per GPU except Voxtral-Small-24B-2507, which shards across two with tensor parallelism; the five cascades add only a single shared Whisper-Large-v3 recognizer, each then deciding with an already-hosted model. Table~\ref{tab:latency} gives each system's per-decision and per-clip latency percentiles, measured with one clip in flight and all of its decisions requested at once; a cascade's decision includes the shared recognizer time.

\input{tables/latency.tex}

Figure~\ref{fig:prompt} shows the two evaluation prompts for a Choice task, one for an audio-language model and one for a cascade's decider, which differ only in the system text and in whether the clip or its transcript is given. The clip is attached before the text, split into consecutive segments of at most 30~s for the Gemma models and sent whole to the Voxtral models, and the context line is omitted when an item has none. A Noul question lists its true and false clarifications as (Y) and (N) and ends with ``Answer with Y (yes) or N (no).'', and a Score question lists its levels from low to high and ends with ``Answer with the letter of the best level.'' The Voxtral models, which reject a separate system message alongside audio, receive the system text at the start of the user turn instead.

\begin{figure}[h!]
\centering
\fbox{\parbox{0.94\columnwidth}{\small
\textit{Audio-language model}\\[0.4em]
\textbf{System:} You answer one question about a spoken audio clip. Use only the clip and the given context. Reply with exactly one of the allowed labels and nothing else.\\[0.6em]
\textbf{User:} $\langle$audio clip$\rangle$\\[0.6em]
Context: $\langle$out-of-band context$\rangle$\\[0.6em]
Question: $\langle$question instructions$\rangle$\\
(A) $\langle$option name$\rangle$: $\langle$option description$\rangle$\\
(B) $\langle$option name$\rangle$: $\langle$option description$\rangle$\\
\ldots\\
Answer with the letter of the best option.
}}

\medskip
\fbox{\parbox{0.94\columnwidth}{\small
\textit{Cascade decider}\\[0.4em]
\textbf{System:} You answer one question about a transcript of a spoken clip. Use only the transcript and the given context. Reply with exactly one of the allowed labels and nothing else.\\[0.6em]
\textbf{User:} Context: $\langle$out-of-band context$\rangle$\\[0.6em]
Transcript: $\langle$recognizer output$\rangle$\\[0.6em]
Question: $\langle$question instructions$\rangle$\\
(A) $\langle$option name$\rangle$: $\langle$option description$\rangle$\\
(B) $\langle$option name$\rangle$: $\langle$option description$\rangle$\\
\ldots\\
Answer with the letter of the best option.
}}
\caption{The evaluation prompts for a Choice task, for an audio-language model and for a cascade's decider, with placeholders in angle brackets. Guided decoding limits the reply to the option letters.}
\label{fig:prompt}
\end{figure}

\section{SpeechDecisionBench Slices}
\label{app:full-slices}

This appendix gives the full Gemma-4-12B-IT slices behind the configuration analysis of Section~\ref{sec:experiments}, organized by card layer and followed by the clip's scale; each table entry carries its 95\% bootstrap confidence interval.

\subsection{Decision Layer}
\label{app:full-decision}

\begin{figure}[h!]
\centering
\includegraphics[width=0.9\columnwidth]{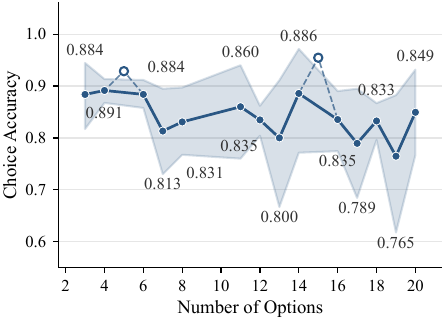}
\caption{Gemma-4-12B-IT Choice accuracy by number of options, with a dashed line through every count and hollow markers for counts under 30 decisions, shown without an interval. It dips modestly beyond six options.}
\label{fig:answersize}
\end{figure}

\begin{figure}[h!]
\centering
\includegraphics[width=0.9\columnwidth]{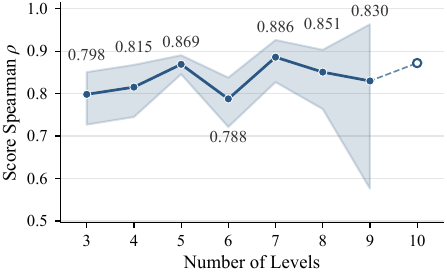}
\caption{Gemma-4-12B-IT Score Spearman correlation by number of levels, with hollow markers for scales under 30 decisions as in Figure~\ref{fig:answersize}. It shows no clear trend as the scale grows.}
\label{fig:answersizescore}
\end{figure}

The answer space, the number of options or levels, completes the decision layer. Figure~\ref{fig:answersize} shows Choice accuracy against the option count: it holds at about 0.88 to 0.89 at three, four, and six options and dips to about 0.83 at the densely populated 12, 16, and 18 options, the other larger counts spreading from 0.76 to 0.89 with wider intervals, while the two sparse counts, 5 and 15 options with under 30 decisions each, sit at 0.93 and 0.95. Figure~\ref{fig:answersizescore} shows the Score Spearman rank correlation staying between about 0.79 and 0.89 from three to nine levels with no clear trend as the scale grows, and the sparse ten-level scale falls within that range. A larger answer space thus makes the Choice decision only mildly harder for this model, though every system loses accuracy on sets of 11 to 20 options (Section~\ref{sec:experiments}), and it barely moves Score; what makes an ordinal decision hard is as much how finely the levels divide the underlying meaning as how many of them there are.

\subsection{Complexity Layer}
\label{app:full-complexity}

Table~\ref{tab:complexity} gives the per-slice ODS by semantic challenge, out-of-band context, prior state, and interaction structure. Each factor spans only about 0.02 to 0.03 ODS, and no two of its values separate beyond overlapping confidence intervals. The softest slices are direct phrasing, system-constraint context, a pending confirmation as prior state, and multiparty interaction.

\input{tables/complexity.tex}

\subsection{Speech Layer}
\label{app:full-speech}

Table~\ref{tab:speech} gives the per-slice ODS across speaker accent and gender, speaking rate, acoustic environment, and transmission channel. Every slice falls between about 0.87 and 0.91, and no two values of a factor separate beyond overlapping confidence intervals. Even the lowest slices, such as clipping with packet loss, mild noise, VoIP, and fast speech, sit only about 0.03 below clean or studio speech.

\input{tables/speech.tex}

\subsection{Clip Scale}
\label{app:full-scale}

\begin{figure}[h!]
\centering
\includegraphics[width=0.9\columnwidth]{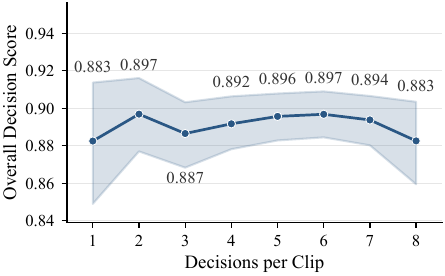}
\caption{Gemma-4-12B-IT ODS by decisions per clip. It stays in a narrow band as a clip carries more decisions.}
\label{fig:decisions}
\end{figure}

\begin{figure}[h!]
\centering
\includegraphics[width=0.9\columnwidth]{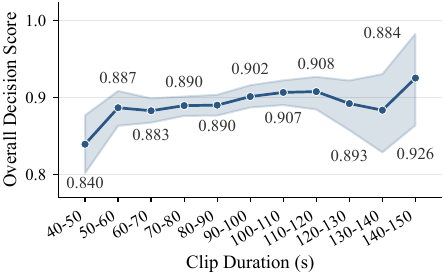}
\caption{Gemma-4-12B-IT ODS by clip duration. It stays in a narrow band from 50 to 140 seconds.}
\label{fig:durationods}
\end{figure}

\begin{figure}[h!]
\centering
\includegraphics[width=0.9\columnwidth]{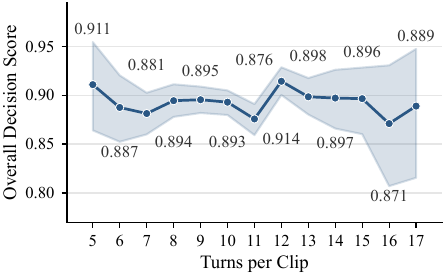}
\caption{Gemma-4-12B-IT ODS by speaker turns per clip. It holds across five to seventeen turns.}
\label{fig:turns}
\end{figure}

The clip's scale adds little difficulty. We check whether the benchmark's multi-decision, multi-turn clips themselves erode the decision, and ODS stays within about 0.87 to 0.91 along all three scale axes: as a clip carries one to eight decisions (Figure~\ref{fig:decisions}), runs from 50 to 140 seconds (Figure~\ref{fig:durationods}), or has five to seventeen speaker turns (Figure~\ref{fig:turns}); only the two end bins of duration fall outside it, the shortest plotted bin (40 to 50~s) at 0.84 and the 140 to 150~s bin, on 55 decisions, at 0.93. The cost stays small, so the multi-question, multi-turn design widens coverage cheaply without making each decision much harder.

\section{SpeechDecisionBench-Challenge Analysis}
\label{app:challenge-slices}

We first place all ten systems on the SpeechDecisionBench-Challenge subset by ODS and latency, then repeat the configuration analysis of Section~\ref{sec:experiments} on the subset, scored with Voxtral-Small-24B-2507, the strongest audio-language model on the subset and one that shares no weights with the difficulty panel. Each bar of the slice figures is annotated with the number of subset decisions it pools, and a lower ODS marks a harder slice.

\subsection{Latency Trade-Off}
\label{app:challenge-latency}

\begin{figure}[t]
\centering
\includegraphics[width=\columnwidth]{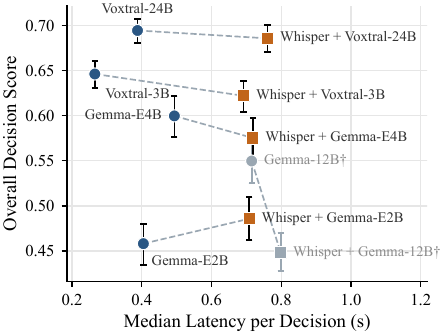}
\caption{SpeechDecisionBench-Challenge ODS against median latency per decision on the subset, as in Figure~\ref{fig:latency}. The two Gemma-4-12B-IT systems ($\dagger$) are grayed, since the difficulty bands were set partly against that model.}
\label{fig:challenge-latency}
\end{figure}

On the subset, deciding directly from audio holds up better than on the full set (Figure~\ref{fig:challenge-latency}). Both Voxtral audio models and Gemma-4-E4B-IT now match or edge out their same-weights cascades, by up to 0.02 ODS within the confidence intervals, at lower latency: Voxtral-Small-24B-2507 matches its cascade at 0.69 ODS in 0.39 against 0.76~s per decision. Among the ranked systems, only the E2B cascade stays ahead of its audio twin, by 0.03 ODS, also within the confidence intervals.

\subsection{Decision Layer}
\label{app:challenge-decision}

\begin{figure}[h!]
\centering
\includegraphics[width=\columnwidth]{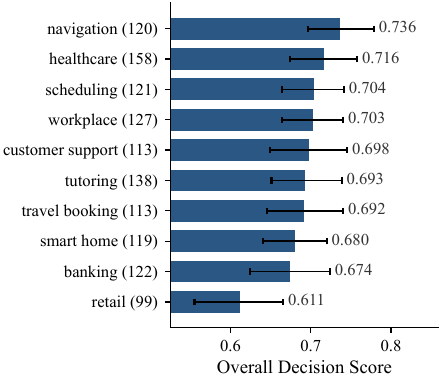}
\caption{Voxtral-Small-24B-2507 ODS on the SpeechDecisionBench-Challenge subset by scenario. The domain moves the decision far less than the task.}
\label{fig:challenge-scenario}
\end{figure}

\begin{figure}[h!]
\centering
\includegraphics[width=\columnwidth]{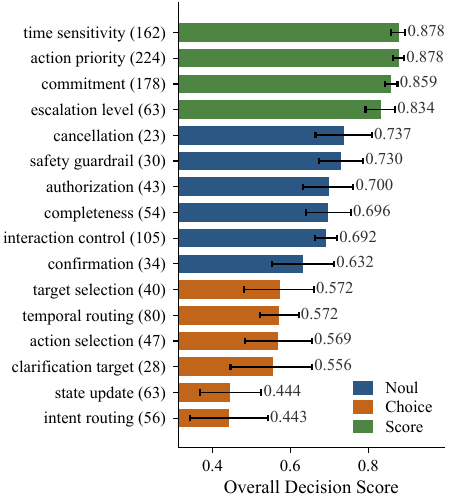}
\caption{Voxtral-Small-24B-2507 ODS on the SpeechDecisionBench-Challenge subset by task, colored by decision type. The Choice tasks, led by intent routing and state update, dominate the hard end, while the ordinal Score tasks keep the highest ODS through partial credit.}
\label{fig:challenge-task}
\end{figure}

As on the full set, the scenario domain moves the decision far less than the task (Figures~\ref{fig:challenge-scenario} and~\ref{fig:challenge-task}). The task spreads widest, from 0.44 to 0.88, and the decision types separate cleanly: all six Choice tasks hold the hard end, led by intent routing and state update (on 56 and 63 decisions), whereas all four ordinal Score tasks keep the highest ODS, since their ranked-probability credit tolerates a near-miss level.

\subsection{Complexity Layer}
\label{app:challenge-complexity}

\begin{figure}[h!]
\centering
\includegraphics[width=\columnwidth]{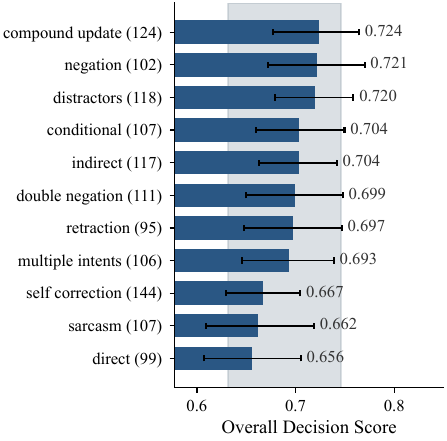}
\caption{Voxtral-Small-24B-2507 ODS on the SpeechDecisionBench-Challenge subset by challenge type, with a shaded band spanning the ODS range across all acoustic and channel slices on the subset. As on the full set, the challenges stay inside the band, with direct items, sarcasm, and self-correction the hardest.}
\label{fig:challenge-challenge}
\end{figure}

\begin{figure}[h!]
\centering
\includegraphics[width=\columnwidth]{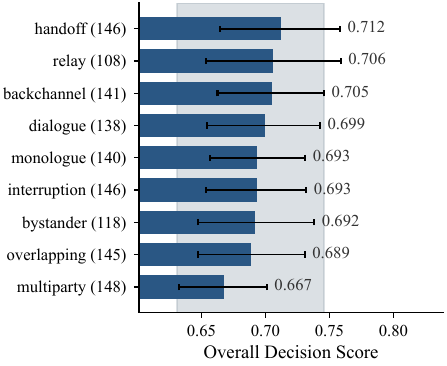}
\caption{Voxtral-Small-24B-2507 ODS on the SpeechDecisionBench-Challenge subset by interaction type, with a shaded band spanning the ODS range across all acoustic and channel slices on the subset. Multiparty, overlapping, and bystander speech are hardest, and handoff is easiest.}
\label{fig:challenge-interaction}
\end{figure}

The semantic challenge spans a wider range on the subset than on the full set (Figure~\ref{fig:challenge-challenge}), with the plainly phrased \emph{direct} items, sarcasm, and self-correction the hardest and compound updates, negation, and distractors the easiest. As on the full set, this range sits entirely inside the acoustic and channel band shaded behind the bars, though the wide band largely reflects the small acoustic and channel slices on the subset (37 to 181 decisions, with its edges on 39 and 94). Interaction structure spans a narrower range than the scenario's (Figure~\ref{fig:challenge-interaction}), with multiparty, overlapping, and bystander speech the hardest and handoff the easiest.

\end{document}

%% file: tables/results.tex
\begin{table*}[t]
\centering
\small
\resizebox{\textwidth}{!}{%
\begin{tabular}{@{}l*{10}{c}@{}}
\toprule
 & & \multicolumn{3}{c}{\textbf{Noul}} & \multicolumn{2}{c}{\textbf{Choice}} & \multicolumn{3}{c}{\textbf{Score}} & \\
\cmidrule(lr){3-5}\cmidrule(lr){6-7}\cmidrule(lr){8-10}
\textbf{System} & \textbf{ODS}$\uparrow$ & Acc$\uparrow$ & AUC$\uparrow$ & Brier$\downarrow$ & Acc$\uparrow$ & Brier$\downarrow$ & $\rho\uparrow$ & nMAE$\downarrow$ & RPS$\downarrow$ & Lat (s)$\downarrow$ \\
\midrule
Whisper + Voxtral-Small-24B-2507 & \textbf{90.7\ci{0.4}} & 88.9\ci{1.1} & 96.1\ci{0.6} & \phantom{0}\textbf{8.1\ci{0.6}} & 83.9\ci{1.3} & \underline{12.2\ci{0.8}} & \underline{88.6\ci{1.6}} & 12.8\ci{0.6} & \phantom{0}\underline{7.6\ci{0.5}} & 0.76 \\
Whisper + Gemma-4-12B-IT & \underline{90.6\ci{0.5}} & \textbf{90.3\ci{1.1}} & \textbf{97.6\ci{0.4}} & \phantom{0}\underline{9.2\ci{1.0}} & \textbf{88.9\ci{1.1}} & \phantom{0}\textbf{9.9\ci{1.0}} & \textbf{89.6\ci{1.5}} & \textbf{10.0\ci{0.7}} & \phantom{0}9.0\ci{0.8} & 0.79 \\
Gemma-4-12B-IT & 89.3\ci{0.6} & \underline{89.3\ci{1.2}} & \underline{96.7\ci{0.6}} & \phantom{0}9.7\ci{1.1} & \underline{85.6\ci{1.2}} & 12.5\ci{1.1} & 85.8\ci{2.1} & \underline{12.1\ci{0.8}} & \phantom{0}9.9\ci{0.8} & 0.73 \\
Voxtral-Small-24B-2507 & 88.7\ci{0.4} & 85.5\ci{1.3} & 94.2\ci{0.8} & 11.7\ci{0.6} & 79.7\ci{1.4} & 14.8\ci{0.9} & 88.5\ci{1.5} & 13.0\ci{0.6} & \phantom{0}\textbf{7.5\ci{0.5}} & \underline{0.40} \\
Whisper + Gemma-4-E4B-IT & 87.8\ci{0.6} & 88.7\ci{1.2} & 95.5\ci{0.7} & 10.1\ci{1.1} & 82.6\ci{1.3} & 15.7\ci{1.1} & 85.8\ci{2.0} & 12.9\ci{0.8} & 10.9\ci{0.8} & 0.72 \\
Gemma-4-E4B-IT & 85.3\ci{0.6} & 85.8\ci{1.4} & 92.2\ci{1.1} & 13.0\ci{1.2} & 76.6\ci{1.5} & 19.8\ci{1.2} & 81.6\ci{2.5} & 14.8\ci{0.9} & 11.4\ci{0.8} & 0.50 \\
Voxtral-Mini-3B-2507 & 81.6\ci{0.5} & 77.5\ci{1.6} & 86.1\ci{1.4} & 15.1\ci{0.8} & 61.4\ci{1.7} & 28.4\ci{1.1} & 79.2\ci{2.5} & 17.3\ci{0.8} & 11.5\ci{0.7} & \textbf{0.27} \\
Whisper + Voxtral-Mini-3B-2507 & 81.4\ci{0.6} & 78.0\ci{1.5} & 88.6\ci{1.2} & 15.0\ci{0.9} & 62.9\ci{1.7} & 27.5\ci{1.1} & 73.9\ci{2.9} & 20.2\ci{0.8} & 13.3\ci{0.7} & 0.69 \\
Whisper + Gemma-4-E2B-IT & 76.0\ci{0.7} & 80.2\ci{1.4} & 89.2\ci{1.2} & 17.3\ci{1.3} & 63.2\ci{1.7} & 35.2\ci{1.6} & 67.9\ci{3.6} & 21.5\ci{1.1} & 19.4\ci{1.1} & 0.71 \\
Gemma-4-E2B-IT & 67.7\ci{0.9} & 68.9\ci{1.7} & 77.7\ci{1.7} & 28.4\ci{1.6} & 53.4\ci{1.7} & 43.5\ci{1.7} & 54.8\ci{4.2} & 27.2\ci{1.2} & 24.9\ci{1.2} & 0.41 \\
\bottomrule
\end{tabular}%
}
\caption{Results on SpeechDecisionBench, ordered by ODS, with 95\% bootstrap confidence-interval half-widths. Scoring metrics are shown $\times 100$, and latency is the median per-decision time in seconds. \textbf{Bold} and \underline{underline} mark the best and second best per column. Whisper denotes Whisper-Large-v3.}
\label{tab:results}
\end{table*}

%% file: tables/challenge.tex
\begin{table*}[t]
\centering
\small
\resizebox{\textwidth}{!}{%
\begin{tabular}{@{}l*{10}{c}@{}}
\toprule
 & & \multicolumn{3}{c}{\textbf{Noul}} & \multicolumn{2}{c}{\textbf{Choice}} & \multicolumn{3}{c}{\textbf{Score}} & \\
\cmidrule(lr){3-5}\cmidrule(lr){6-7}\cmidrule(lr){8-10}
\textbf{System} & \textbf{ODS}$\uparrow$ & Acc$\uparrow$ & AUC$\uparrow$ & Brier$\downarrow$ & Acc$\uparrow$ & Brier$\downarrow$ & $\rho\uparrow$ & nMAE$\downarrow$ & RPS$\downarrow$ & Lat (s)$\downarrow$ \\
\midrule
Voxtral-Small-24B-2507 & \textbf{69.5\ci{1.4}} & \underline{48.4\ci{5.7}} & \underline{55.4\ci{6.7}} & \textbf{30.6\ci{2.2}} & 31.5\ci{5.3} & \underline{47.8\ci{3.4}} & \underline{80.8\ci{3.7}} & \textbf{19.6\ci{1.1}} & \textbf{13.2\ci{0.9}} & \underline{0.39} \\
Whisper + Voxtral-Small-24B-2507 & \underline{68.6\ci{1.5}} & 46.4\ci{5.5} & 49.6\ci{6.4} & 33.3\ci{2.7} & \textbf{34.1\ci{5.1}} & \textbf{47.6\ci{3.5}} & \textbf{80.9\ci{3.9}} & \underline{19.6\ci{1.1}} & \underline{13.3\ci{0.9}} & 0.76 \\
Voxtral-Mini-3B-2507 & 64.6\ci{1.5} & 46.0\ci{5.6} & 50.4\ci{7.4} & \underline{33.0\ci{2.9}} & 21.7\ci{4.6} & 56.5\ci{3.2} & 69.1\ci{5.3} & 22.7\ci{1.4} & 16.7\ci{1.3} & \textbf{0.27} \\
Whisper + Voxtral-Mini-3B-2507 & 62.2\ci{1.7} & 41.5\ci{5.8} & 50.2\ci{6.9} & 38.6\ci{3.5} & 23.6\ci{4.5} & 56.5\ci{3.5} & 64.7\ci{5.6} & 24.8\ci{1.3} & 18.2\ci{1.1} & 0.69 \\
Gemma-4-E4B-IT & 60.0\ci{2.2} & \textbf{60.6\ci{5.4}} & \textbf{57.2\ci{6.6}} & 37.5\ci{4.8} & 26.4\ci{4.6} & 62.3\ci{4.2} & 68.5\ci{5.3} & 24.4\ci{1.4} & 20.2\ci{1.3} & 0.49 \\
Whisper + Gemma-4-E4B-IT & 57.5\ci{2.4} & 47.1\ci{5.5} & 51.4\ci{6.9} & 46.4\ci{5.3} & \underline{32.5\ci{5.0}} & 60.4\ci{4.7} & 73.1\ci{4.6} & 23.2\ci{1.4} & 20.6\ci{1.4} & 0.72 \\
\textcolor{gray}{Gemma-4-12B-IT\textsuperscript{$\dagger$}} & \textcolor{gray}{55.0\ci{2.3}} & \textcolor{gray}{46.0\ci{5.7}} & \textcolor{gray}{52.7\ci{6.9}} & \textcolor{gray}{49.8\ci{5.2}} & \textcolor{gray}{28.3\ci{4.7}} & \textcolor{gray}{64.9\ci{4.3}} & \textcolor{gray}{71.1\ci{5.0}} & \textcolor{gray}{23.7\ci{1.4}} & \textcolor{gray}{20.3\ci{1.4}} & \textcolor{gray}{0.72} \\
Whisper + Gemma-4-E2B-IT & 48.6\ci{2.4} & 41.2\ci{5.9} & 47.5\ci{7.6} & 52.6\ci{5.3} & 21.7\ci{4.5} & 74.8\ci{4.6} & 56.0\ci{6.8} & 28.9\ci{1.8} & 26.8\ci{1.8} & 0.71 \\
Gemma-4-E2B-IT & 45.8\ci{2.3} & 39.1\ci{5.6} & 51.4\ci{7.2} & 56.7\ci{5.2} & 21.0\ci{4.4} & 73.8\ci{4.2} & 41.0\ci{7.8} & 33.9\ci{1.8} & 32.0\ci{1.8} & 0.40 \\
\textcolor{gray}{Whisper + Gemma-4-12B-IT\textsuperscript{$\dagger$}} & \textcolor{gray}{44.8\ci{2.1}} & \textcolor{gray}{28.0\ci{4.8}} & \textcolor{gray}{24.8\ci{5.6}} & \textcolor{gray}{68.4\ci{4.7}} & \textcolor{gray}{18.2\ci{4.2}} & \textcolor{gray}{74.7\ci{4.0}} & \textcolor{gray}{73.7\ci{4.4}} & \textcolor{gray}{24.5\ci{1.3}} & \textcolor{gray}{22.5\ci{1.4}} & \textcolor{gray}{0.80} \\
\bottomrule
\end{tabular}%
}
\par\smallskip
{\footnotesize\raggedright $\dagger$ The difficulty bands are set by a weak student (Gemma-4-12B-IT) and a strong student (Gemma-4-31B-IT), so SpeechDecisionBench-Challenge is partly selected against the Gemma family; we gray out the two Gemma-4-12B-IT systems and leave them unranked.\par}
\caption{Results on SpeechDecisionBench-Challenge, ordered by ODS, with 95\% bootstrap confidence-interval half-widths. Scoring metrics are shown $\times 100$, and latency is the median per-decision time in seconds. \textbf{Bold} and \underline{underline} mark the best and second best per column among the ranked systems. Whisper denotes Whisper-Large-v3.}
\label{tab:challenge}
\end{table*}

%% file: tables/composition.tex
\begin{table*}[t]
\centering
\small
\begin{tabular}{@{}l@{\hspace{1em}}l@{\hspace{1em}}l@{\hspace{1em}}l@{}}
\toprule
\begin{tabular}[t]{@{}lr@{}}
\textbf{Value} & \textbf{\%} \\
\midrule
\multicolumn{2}{@{}l}{\textit{Decision Type}} \\
Noul & 36.5 \\
Choice & 40.5 \\
Score & 23.0 \\
\addlinespace \multicolumn{2}{@{}l}{\textit{Scenario}} \\
healthcare & 11.8 \\
tutoring & 11.0 \\
scheduling & 10.2 \\
customer support & 10.0 \\
banking & 9.9 \\
workplace & 9.8 \\
smart home & 9.7 \\
navigation & 9.5 \\
travel booking & 9.3 \\
retail & 8.7 \\
\addlinespace \multicolumn{2}{@{}l}{\textit{Task}} \\
target selection & 7.1 \\
state update & 7.1 \\
intent routing & 6.9 \\
action selection & 6.6 \\
clarification target & 6.5 \\
completeness & 6.4 \\
confirmation & 6.4 \\
temporal routing & 6.2 \\
action priority & 6.1 \\
cancellation & 6.0 \\
safety guardrail & 6.0 \\
time sensitivity & 5.9 \\
escalation level & 5.8 \\
interaction control & 5.8 \\
authorization & 5.8 \\
commitment & 5.2 \\
\end{tabular}
&
\begin{tabular}[t]{@{}lr@{}}
\textbf{Value} & \textbf{\%} \\
\midrule
\multicolumn{2}{@{}l}{\textit{Count}} \\
normal & 59.9 \\
few & 15.4 \\
many & 14.4 \\
extreme & 10.3 \\
\addlinespace \multicolumn{2}{@{}l}{\textit{Answer}} \\
random & 40.5 \\
false & 20.5 \\
true & 16.0 \\
high & 8.2 \\
low & 7.8 \\
middle & 7.0 \\
\addlinespace \multicolumn{2}{@{}l}{\textit{Challenge}} \\
indirect & 9.6 \\
conditional & 9.5 \\
double negation & 9.5 \\
compound update & 9.4 \\
self correction & 9.4 \\
distractors & 9.3 \\
negation & 9.3 \\
direct & 8.8 \\
retraction & 8.6 \\
sarcasm & 8.5 \\
multiple intents & 8.4 \\
\addlinespace \multicolumn{2}{@{}l}{\textit{Context}} \\
none & 27.7 \\
user profile & 15.1 \\
temporal context & 15.1 \\
entity anchor & 14.5 \\
system constraint & 14.1 \\
irrelevant noise & 13.4 \\
\end{tabular}
&
\begin{tabular}[t]{@{}lr@{}}
\textbf{Value} & \textbf{\%} \\
\midrule
\multicolumn{2}{@{}l}{\textit{State}} \\
conflicting history & 17.9 \\
previous command & 17.4 \\
latest effective & 16.5 \\
missing info & 15.4 \\
multi turn update & 15.3 \\
pending confirmation & 14.5 \\
none & 3.1 \\
\addlinespace \multicolumn{2}{@{}l}{\textit{Interaction}} \\
interruption & 11.9 \\
overlapping & 11.9 \\
handoff & 11.4 \\
multiparty & 11.2 \\
dialogue & 11.1 \\
relay & 11.0 \\
backchannel & 10.8 \\
bystander & 10.5 \\
monologue & 10.2 \\
\addlinespace \multicolumn{2}{@{}l}{\textit{Accent}} \\
American & 48.9 \\
American + British & 42.7 \\
British & 8.4 \\
\addlinespace \multicolumn{2}{@{}l}{\textit{Gender}} \\
female + male & 56.8 \\
female & 26.3 \\
male & 16.9 \\
\addlinespace \multicolumn{2}{@{}l}{\textit{Rate}} \\
normal & 32.1 \\
normal + slow & 24.1 \\
fast + normal & 23.4 \\
fast + slow & 6.7 \\
mixed & 4.9 \\
slow & 4.7 \\
fast & 4.2 \\
\end{tabular}
&
\begin{tabular}[t]{@{}lr@{}}
\textbf{Value} & \textbf{\%} \\
\midrule
\multicolumn{2}{@{}l}{\textit{Acoustics}} \\
mixed & 14.1 \\
clean & 12.3 \\
clean + mild noise & 9.5 \\
clean + reverberant & 9.3 \\
clean + heavy noise & 8.8 \\
clean + distant & 8.4 \\
distant + reverberant & 4.8 \\
distant + heavy noise & 4.2 \\
mild noise + reverberant & 4.0 \\
heavy noise + mild noise & 3.8 \\
distant + mild noise & 3.7 \\
distant & 3.7 \\
heavy noise + reverberant & 3.7 \\
reverberant & 3.5 \\
mild noise & 3.3 \\
heavy noise & 3.1 \\
\addlinespace \multicolumn{2}{@{}l}{\textit{Channel}} \\
mixed & 15.3 \\
studio & 12.3 \\
studio + telephony & 9.4 \\
clipping + studio & 8.9 \\
packet loss + studio & 8.8 \\
studio + VoIP & 8.8 \\
clipping + telephony & 4.5 \\
packet loss + telephony & 4.2 \\
clipping + packet loss & 3.8 \\
clipping + VoIP & 3.7 \\
telephony + VoIP & 3.7 \\
packet loss & 3.6 \\
packet loss + VoIP & 3.4 \\
telephony & 3.4 \\
VoIP & 3.4 \\
clipping & 2.7 \\
\end{tabular}
\\
\bottomrule
\end{tabular}
\caption{Composition of the SpeechDecisionBench cards, ordered by layer. Decision type, task, count, and answer are shares of the 7{,}672 decisions, and the scenario, complexity, and speech cards are shares of the 1{,}901 clips. Speech values join the conditions of a clip's speakers, with three-way rate, acoustic, and channel mixes pooled as ``mixed''.}
\label{tab:composition}
\end{table*}

%% file: tables/challenge_composition.tex
\begin{table*}[t]
\centering
\small
\begin{tabular}{@{}l@{\hspace{1em}}l@{\hspace{1em}}l@{\hspace{1em}}l@{}}
\toprule
\begin{tabular}[t]{@{}lr@{}}
\textbf{Value} & \textbf{\%} \\
\midrule
\multicolumn{2}{@{}l}{\textit{Decision Type}} \\
Noul & 23.5 \\
Choice & 25.5 \\
Score & 51.0 \\
\addlinespace \multicolumn{2}{@{}l}{\textit{Scenario}} \\
healthcare & 12.7 \\
tutoring & 11.2 \\
workplace & 10.4 \\
smart home & 10.1 \\
banking & 9.9 \\
customer support & 9.7 \\
navigation & 9.6 \\
scheduling & 9.5 \\
travel booking & 8.7 \\
retail & 8.2 \\
\addlinespace \multicolumn{2}{@{}l}{\textit{Task}} \\
action priority & 18.2 \\
commitment & 14.5 \\
time sensitivity & 13.2 \\
interaction control & 8.5 \\
temporal routing & 6.5 \\
state update & 5.1 \\
escalation level & 5.1 \\
intent routing & 4.6 \\
completeness & 4.4 \\
action selection & 3.8 \\
authorization & 3.5 \\
target selection & 3.3 \\
confirmation & 2.8 \\
safety guardrail & 2.4 \\
clarification target & 2.3 \\
cancellation & 1.9 \\
\end{tabular}
&
\begin{tabular}[t]{@{}lr@{}}
\textbf{Value} & \textbf{\%} \\
\midrule
\multicolumn{2}{@{}l}{\textit{Count}} \\
normal & 60.2 \\
few & 13.2 \\
many & 18.6 \\
extreme & 8.0 \\
\addlinespace \multicolumn{2}{@{}l}{\textit{Answer}} \\
random & 25.5 \\
middle & 18.1 \\
high & 18.0 \\
true & 15.2 \\
low & 14.8 \\
false & 8.3 \\
\addlinespace \multicolumn{2}{@{}l}{\textit{Challenge}} \\
self correction & 11.5 \\
compound update & 10.9 \\
distractors & 9.3 \\
sarcasm & 9.2 \\
double negation & 8.6 \\
conditional & 8.6 \\
indirect & 8.6 \\
multiple intents & 8.5 \\
negation & 8.3 \\
direct & 8.3 \\
retraction & 8.3 \\
\addlinespace \multicolumn{2}{@{}l}{\textit{Context}} \\
none & 28.3 \\
user profile & 15.2 \\
entity anchor & 14.6 \\
system constraint & 14.4 \\
temporal context & 14.0 \\
irrelevant noise & 13.5 \\
\end{tabular}
&
\begin{tabular}[t]{@{}lr@{}}
\textbf{Value} & \textbf{\%} \\
\midrule
\multicolumn{2}{@{}l}{\textit{State}} \\
previous command & 17.8 \\
conflicting history & 17.0 \\
latest effective & 16.8 \\
pending confirmation & 15.8 \\
multi turn update & 15.6 \\
missing info & 15.3 \\
none & 1.8 \\
\addlinespace \multicolumn{2}{@{}l}{\textit{Interaction}} \\
interruption & 12.4 \\
overlapping & 11.8 \\
handoff & 11.7 \\
multiparty & 11.7 \\
monologue & 11.3 \\
backchannel & 11.1 \\
dialogue & 10.5 \\
bystander & 10.2 \\
relay & 9.3 \\
\addlinespace \multicolumn{2}{@{}l}{\textit{Accent}} \\
American & 49.3 \\
American + British & 40.9 \\
British & 9.8 \\
\addlinespace \multicolumn{2}{@{}l}{\textit{Gender}} \\
female + male & 55.8 \\
female & 27.3 \\
male & 17.0 \\
\addlinespace \multicolumn{2}{@{}l}{\textit{Rate}} \\
normal & 30.4 \\
normal + slow & 24.8 \\
fast + normal & 23.6 \\
fast + slow & 6.7 \\
mixed & 5.8 \\
slow & 4.4 \\
fast & 4.4 \\
\end{tabular}
&
\begin{tabular}[t]{@{}lr@{}}
\textbf{Value} & \textbf{\%} \\
\midrule
\multicolumn{2}{@{}l}{\textit{Acoustics}} \\
mixed & 14.6 \\
clean & 12.5 \\
clean + mild noise & 9.1 \\
clean + reverberant & 8.7 \\
clean + distant & 7.9 \\
clean + heavy noise & 7.7 \\
distant + reverberant & 5.3 \\
heavy noise + reverberant & 4.6 \\
mild noise + reverberant & 4.5 \\
reverberant & 4.4 \\
distant + heavy noise & 4.0 \\
heavy noise + mild noise & 3.9 \\
mild noise & 3.7 \\
distant + mild noise & 3.2 \\
distant & 3.0 \\
heavy noise & 2.9 \\
\addlinespace \multicolumn{2}{@{}l}{\textit{Channel}} \\
mixed & 15.1 \\
studio & 12.0 \\
studio + telephony & 10.3 \\
packet loss + studio & 9.2 \\
studio + VoIP & 8.8 \\
clipping + studio & 8.0 \\
VoIP & 4.8 \\
packet loss + telephony & 4.0 \\
clipping + packet loss & 3.9 \\
clipping + telephony & 3.9 \\
telephony + VoIP & 3.8 \\
telephony & 3.5 \\
clipping + VoIP & 3.4 \\
packet loss + VoIP & 3.2 \\
packet loss & 3.1 \\
clipping & 3.0 \\
\end{tabular}
\\
\bottomrule
\end{tabular}
\caption{Composition of the SpeechDecisionBench-Challenge cards, ordered by layer. Decision type, task, count, and answer are shares of the 1{,}230 medium and hard decisions, and the scenario, complexity, and speech cards are shares of the 895 clips that carry at least one of them. Speech values join the conditions of a clip's speakers, with three-way rate, acoustic, and channel mixes pooled as ``mixed''.}
\label{tab:challenge-composition}
\end{table*}

%% file: tables/latency.tex
\begin{table*}[t]
\centering
\small
\begin{tabular*}{\textwidth}{@{\extracolsep{\fill}}l*{8}{c}@{}}
\toprule
 & \multicolumn{4}{c}{\textbf{Per Decision}} & \multicolumn{4}{c}{\textbf{Per Clip}} \\
\cmidrule(lr){2-5}\cmidrule(lr){6-9}
\textbf{System} & P50$\downarrow$ & P90$\downarrow$ & P95$\downarrow$ & P99$\downarrow$ & P50$\downarrow$ & P90$\downarrow$ & P95$\downarrow$ & P99$\downarrow$ \\
\midrule
Voxtral-Mini-3B-2507 & \textbf{0.27} & \textbf{0.39} & \textbf{0.42} & \textbf{0.51} & \textbf{0.26} & \textbf{0.39} & \textbf{0.43} & \textbf{0.51} \\
Voxtral-Small-24B-2507 & \underline{0.40} & \underline{0.51} & \underline{0.55} & \underline{0.63} & 0.38 & \underline{0.50} & \underline{0.54} & \underline{0.62} \\
Gemma-4-E2B-IT & 0.41 & 0.63 & 0.71 & 0.86 & \underline{0.38} & 0.59 & 0.67 & 0.85 \\
Gemma-4-E4B-IT & 0.50 & 0.80 & 0.90 & 1.10 & 0.47 & 0.74 & 0.84 & 1.10 \\
Whisper + Voxtral-Mini-3B-2507 & 0.69 & 0.79 & 0.82 & 0.87 & 0.68 & 0.78 & 0.81 & 0.87 \\
Whisper + Gemma-4-E2B-IT & 0.71 & 0.81 & 0.84 & 0.90 & 0.69 & 0.79 & 0.82 & 0.88 \\
Whisper + Gemma-4-E4B-IT & 0.72 & 0.82 & 0.85 & 0.91 & 0.70 & 0.80 & 0.84 & 0.91 \\
Gemma-4-12B-IT & 0.73 & 1.45 & 1.69 & 2.73 & 0.67 & 1.32 & 1.81 & 2.80 \\
Whisper + Voxtral-Small-24B-2507 & 0.76 & 0.87 & 0.90 & 0.97 & 0.75 & 0.86 & 0.90 & 0.96 \\
Whisper + Gemma-4-12B-IT & 0.79 & 0.91 & 0.95 & 1.01 & 0.77 & 0.89 & 0.93 & 1.00 \\
\bottomrule
\end{tabular*}
\caption{Latency in seconds per decision and per clip (the time until all of a clip's decisions are back), at the 50th, 90th, 95th, and 99th percentiles, measured in the evaluation run with one clip in flight and its decisions requested at once, ordered by the per-decision P50. \textbf{Bold} and \underline{underline} mark the fastest and second fastest per column. A cascade's decision includes the shared recognizer time. Whisper denotes Whisper-Large-v3.}
\label{tab:latency}
\end{table*}

%% file: tables/complexity.tex
\begin{table*}[t]
\centering
\small
\begin{tabular}{@{}l@{\hspace{1em}}l@{\hspace{1em}}l@{\hspace{1em}}l@{}}
\toprule
\begin{tabular}[t]{@{}lr@{}}
\textbf{Slice} & \textbf{ODS} \\
\midrule
\multicolumn{2}{@{}l}{\textit{Challenge}} \\
negation & 90.3\ci{1.8} \\
conditional & 90.1\ci{1.8} \\
indirect & 89.7\ci{1.8} \\
double negation & 89.6\ci{1.9} \\
compound update & 89.6\ci{1.7} \\
distractors & 89.4\ci{1.8} \\
multiple intents & 89.4\ci{2.0} \\
sarcasm & 88.8\ci{2.0} \\
self correction & 88.4\ci{1.8} \\
retraction & 88.4\ci{2.0} \\
direct & 88.3\ci{2.0} \\
\end{tabular}
&
\begin{tabular}[t]{@{}lr@{}}
\textbf{Slice} & \textbf{ODS} \\
\midrule
\multicolumn{2}{@{}l}{\textit{Context}} \\
entity anchor & 89.9\ci{1.3} \\
irrelevant noise & 89.7\ci{1.5} \\
none & 89.6\ci{1.0} \\
temporal context & 89.3\ci{1.4} \\
user profile & 88.6\ci{1.5} \\
system constraint & 88.2\ci{1.5} \\
\end{tabular}
&
\begin{tabular}[t]{@{}lr@{}}
\textbf{Slice} & \textbf{ODS} \\
\midrule
\multicolumn{2}{@{}l}{\textit{State}} \\
none & 91.6\ci{4.5} \\
multi turn update & 90.0\ci{1.4} \\
latest effective & 89.6\ci{1.3} \\
missing info & 89.2\ci{1.4} \\
previous command & 89.2\ci{1.3} \\
conflicting history & 89.1\ci{1.3} \\
pending confirmation & 88.2\ci{1.6} \\
\end{tabular}
&
\begin{tabular}[t]{@{}lr@{}}
\textbf{Slice} & \textbf{ODS} \\
\midrule
\multicolumn{2}{@{}l}{\textit{Interaction}} \\
relay & 90.6\ci{1.5} \\
interruption & 90.1\ci{1.5} \\
dialogue & 89.6\ci{1.8} \\
monologue & 89.4\ci{1.7} \\
backchannel & 89.2\ci{1.6} \\
overlapping & 89.1\ci{1.7} \\
handoff & 89.1\ci{1.6} \\
bystander & 88.7\ci{1.8} \\
multiparty & 87.8\ci{1.7} \\
\end{tabular}
\\
\bottomrule
\end{tabular}
\caption{Gemma-4-12B-IT ODS ($\times 100$, with 95\% bootstrap confidence-interval half-widths) by semantic challenge, out-of-band context, prior state, and interaction structure. A lower ODS marks a harder slice.}
\label{tab:complexity}
\end{table*}

%% file: tables/speech.tex
\begin{table*}[t]
\centering
\small
\begin{tabular}{@{}l@{\hspace{1em}}l@{\hspace{1em}}l@{}}
\toprule
\begin{tabular}[t]{@{}lr@{}}
\textbf{Slice} & \textbf{ODS} \\
\midrule
\multicolumn{2}{@{}l}{\textit{Accent}} \\
American + British & 89.7\ci{0.8} \\
American & 89.3\ci{0.8} \\
British & 87.0\ci{2.2} \\
\addlinespace \multicolumn{2}{@{}l}{\textit{Gender}} \\
female + male & 89.4\ci{0.8} \\
female & 89.4\ci{1.0} \\
male & 88.7\ci{1.4} \\
\addlinespace \multicolumn{2}{@{}l}{\textit{Rate}} \\
slow & 91.5\ci{2.3} \\
normal & 90.0\ci{0.9} \\
fast + normal & 89.7\ci{1.2} \\
normal + slow & 88.9\ci{1.2} \\
fast + slow & 87.4\ci{2.4} \\
mixed & 87.1\ci{2.8} \\
fast & 86.9\ci{3.0} \\
\end{tabular}
&
\begin{tabular}[t]{@{}lr@{}}
\textbf{Slice} & \textbf{ODS} \\
\midrule
\multicolumn{2}{@{}l}{\textit{Acoustics}} \\
heavy noise & 91.3\ci{2.9} \\
clean + mild noise & 90.3\ci{1.7} \\
clean + heavy noise & 90.2\ci{1.8} \\
clean & 90.2\ci{1.5} \\
mild noise + reverberant & 90.1\ci{2.6} \\
heavy noise + mild noise & 89.8\ci{2.7} \\
distant + heavy noise & 89.5\ci{2.7} \\
reverberant & 89.3\ci{2.7} \\
clean + distant & 89.2\ci{1.9} \\
distant & 88.7\ci{2.9} \\
distant + mild noise & 88.7\ci{3.2} \\
clean + reverberant & 88.7\ci{1.9} \\
distant + reverberant & 88.4\ci{2.8} \\
mixed & 88.4\ci{1.5} \\
heavy noise + reverberant & 87.4\ci{3.2} \\
mild noise & 86.8\ci{3.3} \\
\end{tabular}
&
\begin{tabular}[t]{@{}lr@{}}
\textbf{Slice} & \textbf{ODS} \\
\midrule
\multicolumn{2}{@{}l}{\textit{Channel}} \\
clipping + studio & 91.0\ci{1.8} \\
clipping & 90.9\ci{3.1} \\
studio + telephony & 90.8\ci{1.6} \\
telephony & 90.6\ci{3.0} \\
clipping + telephony & 90.2\ci{2.5} \\
telephony + VoIP & 90.0\ci{2.8} \\
studio & 89.7\ci{1.5} \\
packet loss + telephony & 89.7\ci{2.5} \\
studio + VoIP & 89.3\ci{1.9} \\
packet loss & 88.8\ci{3.1} \\
mixed & 88.7\ci{1.5} \\
packet loss + VoIP & 88.4\ci{3.1} \\
packet loss + studio & 87.6\ci{2.0} \\
clipping + VoIP & 87.0\ci{3.3} \\
VoIP & 86.9\ci{3.1} \\
clipping + packet loss & 86.6\ci{3.2} \\
\end{tabular}
\\
\bottomrule
\end{tabular}
\caption{Gemma-4-12B-IT ODS ($\times 100$, with 95\% bootstrap confidence-interval half-widths) by speaker accent and gender, speaking rate, acoustic environment, and transmission channel. Conditions that differ across a clip's speakers are joined, and three-way mixes pool as mixed. A lower ODS marks a harder slice.}
\label{tab:speech}
\end{table*}